\pdfoutput=1
\documentclass{article}

\usepackage[preprint]{neurips_2025}

\usepackage{amsmath,amssymb,amsfonts,amsthm,mathtools}

\usepackage[utf8]{inputenc}
\usepackage[T1]{fontenc}
\usepackage{hyperref}
\usepackage{url}
\usepackage{booktabs}
\usepackage{nicefrac}
\usepackage{microtype}
\usepackage{xcolor}
\usepackage{graphicx}
\usepackage{subcaption}
\usepackage{multirow}
\usepackage{algorithm}
\usepackage{algorithmic}
\usepackage{enumitem}

\hypersetup{
    colorlinks=true,
    linkcolor=blue!60!black,
    citecolor=blue!60!black,
    urlcolor=blue!60!black
}

\usepackage[capitalize,noabbrev]{cleveref}

\theoremstyle{plain}

\newtheorem{proposition}{Proposition}
\newtheorem{lemma}{Lemma}

\theoremstyle{definition}

\newtheorem{assumption}{Assumption}
\theoremstyle{remark}

\crefname{assumption}{Assumption}{Assumptions}
\Crefname{assumption}{Assumption}{Assumptions}
\crefname{proposition}{Proposition}{Propositions}
\Crefname{proposition}{Proposition}{Propositions}
\crefname{lemma}{Lemma}{Lemmas}
\Crefname{lemma}{Lemma}{Lemmas}

\newcommand{\R}{\mathbb{R}}
\newcommand{\E}{\mathbb{E}}
\newcommand{\Ndist}{\mathcal{N}}
\newcommand{\Sp}{\mathbb{S}}
\newcommand{\tr}{\operatorname{tr}}
\newcommand{\diag}{\operatorname{diag}}
\newcommand{\norm}[1]{\left\|#1\right\|}
\newcommand{\ip}[2]{\left\langle #1, #2 \right\rangle}

\DeclareMathOperator*{\argmax}{arg\,max}

\newcommand{\SWEBP}{\textsc{SW-EBP}}
\newcommand{\AnaCP}{\textsc{AnaCP}}
\newcommand{\LRRGDA}{\textsc{LR-RGDA}}
\newcommand{\GACL}{\textsc{GACL}}
\newcommand{\KLDA}{\textsc{KLDA}}
\newcommand{\SLDA}{\textsc{SLDA}}
\newcommand{\NCM}{\textsc{NCM}}
\newcommand{\Kproto}{K_{\mathrm{proto}}}
\newcommand{\TEB}{T_{\mathrm{EB}}}
\newcommand{\Aridge}{A_{\mathrm{ridge}}}
\newcommand{\Lent}{L_{\mathrm{ent}}}
\newcommand{\deff}{d_{\mathrm{eff}}}
\newcommand{\dmp}{d_{\mathrm{mp}}}
\newcommand{\snull}{s_{\mathrm{null}}}
\newcommand{\rmax}{r_{\max}}
\newcommand{\rhoOAS}{\rho_{\mathrm{OAS}}}
\newcommand{\SigmaW}{\hat{\Sigma}_W}
\newcommand{\SWx}{S_{W,x}}

\newcommand{\GELU}{\mathrm{GELU}}
\newcommand{\normalize}{\mathrm{normalize}}

\title{Spiked-Wishart Predictive QDA with Empirical-Bayes Prototype Projection for Exemplar-Free Class-Incremental Learning}

\author{%
  Jia-Rui Chen \\
  Nanjing University \\
  \texttt{jiaruichen2005@smail.nju.edu.cn}
}

\begin{document}

\maketitle

\begin{abstract}
Exemplar-free class-incremental learning (CIL), which requires a model to learn disjoint sets of classes sequentially without storing past training samples, is a central challenge when deploying pre-trained Vision Transformers.
Analytic continual classifiers avoid catastrophic forgetting by replacing iterative gradient classifier updates with closed-form statistical estimation on fixed or first-session-adapted features.
However, existing analytic CIL approaches suffer from two fundamental statistical limitations: homoscedastic ridge and prototype-replay classifiers ignore class-specific covariance geometry and inject stochastic pseudo-replay variance that breaks task-order invariance, whereas linear-space heteroscedastic discriminant classifiers forfeit nonlinear kernel separability, require manual shrinkage tuning, and suffer from finite-sample rare-class norm bias.
In this work, we propose a new single-stage, replay-free analytic CIL method, called \textbf{Spiked-Wishart Predictive QDA with Empirical-Bayes Prototype Projection (\SWEBP{})}.
Within an Oracle Approximating Shrinkage (OAS) random-feature space, \SWEBP{} combines Random-Matrix-Theory BBP-DGJ ($\Lent$) spiked-covariance QDA with effective-dimension Bayesian predictive marginalization to capture heteroscedastic class geometry while eliminating rare-class plug-in bias, and fuses this generative log-density with a deterministic $C{\times}C$ Empirical-Bayes prototype Wiener filter calibrated into identical nat units via exact canonical Fisher SNR trace matching.
By accumulating strictly additive sufficient statistics with canonical class ordering, \SWEBP{} is algebraically task-order invariant under fixed backbone features and requires no per-dataset shrinkage tuning.
Extensive experiments across 12 benchmarks (3 seeds, 36 runs) and multiple first-session adaptation regimes demonstrate that \SWEBP{} outperforms existing state-of-the-art analytic CIL methods ($83.99\%$ mean Last Accuracy across 5 standard datasets; $12/12$ wins over concurrent low-rank QDA), reduces task-order drift by $7\times\text{--}28\times$ ($\le 0.017\%$), and yields a compact half-state variant that still surpasses full-sized baselines while running $1.66\times$ faster.

\end{abstract}

\section{Introduction}
\label{sec:intro}

Class-incremental learning (CIL), which requires a model to learn a sequence of disjoint visual categories without accessing previously seen training samples, is essential for deploying vision systems in non-stationary environments \citep{rebuffi2017icarl,zhou2024aper}.
Although self-supervised Vision Transformers such as DINO-v2 \citep{oquab2024dinov2} and MoCo-v3 \citep{chen2021mocov3} provide strong transferable representations, sequentially fine-tuning a neural classifier with gradient descent induces severe catastrophic forgetting and recency bias.
We focus on the practical exemplar-free, task-identity-free setting, where neither raw past images nor task labels are available at inference time.

Recently, analytic continual learning \citep{zhuang2022acil,mcdonnell2023ranpac,zhuang2024gacl,momeni2025klda,momeni2025anacp} has emerged as a compelling paradigm for pre-trained model (PTM) CIL.
By keeping the PTM backbone fixed---either frozen or lightly adapted on the first session via First-Session Adaptation (FSA) \citep{zhou2024aper}---and solving the classifier in closed form from incremental sufficient statistics, analytic methods eliminate gradient forgetting, update in seconds, and approach the joint-training upper bound.

Despite this progress, existing analytic CIL classifiers fall into two regimes with complementary statistical weaknesses.
\emph{Homoscedastic ridge and prototype-replay methods} \citep{mcdonnell2023ranpac,zhuang2024gacl,momeni2025klda,momeni2025anacp} assume a shared covariance across classes—underfitting rich multi-sample distributions—and when relying on synthetic Gaussian pseudo-replay \citep{momeni2025anacp}, inject Monte Carlo variance that breaks task-order invariance ($0.12\text{--}0.36\%$ drift).
Conversely, \emph{linear-space heteroscedastic classifiers} \citep{goswami2023fecam,rypesc2024adagauss,rao2026lrrgda} forfeit nonlinear kernel separability, rely on manual shrinkage, and suffer rare-class finite-sample norm bias $\E[\hat{\mu}_c^\top S_0 \hat{\mu}_c] = \mu_c^\top S_0 \mu_c + \tr(S_0\Sigma_c)/n_c$.

In this work, we propose a single-stage, replay-free analytic CIL method, \textbf{Spiked-Wishart Predictive QDA with Empirical-Bayes Prototype Projection (\SWEBP{})}.
Within an Oracle Approximating Shrinkage (OAS) \citep{chen2010oas} random-feature space, a generative branch retains per-class covariance spikes strictly above the Marchenko--Pastur edge \citep{baik2005bbp} under the Donoho--Gavish--Johnstone (DGJ) precision-KL shrinker \citep{donoho2018optimal}, paired with effective-dimension Bayesian predictive marginalization \citep{geisser1964posterior}.
In parallel, a discriminative branch applies an Empirical-Bayes prototype Wiener filter derived from input-space Fisher prototypes and calibrated into exact nat units via canonical Fisher SNR trace matching.
Our main contributions are:
\begin{itemize}[leftmargin=1.3em,itemsep=1pt,topsep=1pt]
    \item \textbf{RMT-thresholded predictive spiked-QDA in OAS-shrunk RKHS:} \SWEBP{} derives an exact $O(D^2)$ moment identity for effective Marchenko--Pastur parameters, retains only statistically significant covariance spikes under DGJ ($\Lent$) shrinkage, and applies effective-dimension predictive marginalization to cancel rare-class plug-in bias with no per-dataset tuning.
    \item \textbf{Replay-free Empirical-Bayes Wiener fusion with exact order invariance:} \SWEBP{} replaces stochastic pseudo-replay with a deterministic $<1\mathrm{ms}$ $C{\times}C$ prototype Wiener filter calibrated into nat units via canonical Fisher SNR matching ($\beta^*$), guaranteeing algebraically exact classifier task-order invariance under disjoint CIL and fixed $\phi_{\mathrm{ptm}}$.
    \item \textbf{Strong accuracy, generality, and systems efficiency:} Across 36 three-seed runs (6 datasets $\times$ 2 ViT backbones), \SWEBP{} reaches $83.99\%$ mean $A_{\mathrm{last}}$ across 5 standard datasets ($12/12$ wins and $+1.31\%$ over concurrent \LRRGDA{}; $32\text{--}40\%$ gap reduction toward Joint PEFT over the best prior analytic baseline), generalizes across \texttt{aper}, \texttt{slca++} ($6/6$), \texttt{none} ($4/4$ DINO-v2), and $T{=}5$ splits, cuts task-order drift $7\times\text{--}28\times$ ($\le 0.017\%$), and yields a $0.55\times$-state, $1.66\times$-faster compact variant that still exceeds full-sized baselines.
\end{itemize}

\section{Related Work and Preliminaries}
\label{sec:related_prelim}

\subsection{Related Work}
\label{sec:related}

\paragraph{Pretrained-Model CIL and First-Session Adaptation.}
Pre-trained Vision Transformers \citep{oquab2024dinov2,chen2021mocov3} have reshaped exemplar-free CIL, where no past images \citep{rebuffi2017icarl} or task identities are available.
APER \citep{zhou2024aper} balances stability and plasticity via First-Session Adaptation (FSA), adapting lightweight bottleneck adapters only in Session~0 before freezing the backbone, while SLCA/SLCA++ \citep{zhang2023slca,zhang2026slcapp}, MOS \citep{sun2025mos}, and LayUP \citep{ahrens2024layup} explore slow-learner alignment, adapter merging, and multi-layer ViT features.
Orthogonal to representation adaptation, \SWEBP{} improves analytic classification across \texttt{aper}, \texttt{slca++}, and frozen (\texttt{none}) backbones.

\paragraph{Analytic and Covariance-Aware Continual Learning.}
Analytic CIL replaces iterative SGD heads with closed-form recursive least squares (ACIL, GACL; \citealp{zhuang2022acil,zhuang2024gacl}).
RanPAC \citep{mcdonnell2023ranpac} lifts PTM features through wide nonlinear random projections ($D{=}10{,}000$), LoRanPAC \citep{peng2025loranpac} applies truncated SVD for long horizons, KLDA \citep{momeni2025klda} pairs Random Fourier Features with streaming LDA, and \AnaCP{} \citep{momeni2025anacp} maps multi-head GELU projections onto whitened prototypes followed by a Stage-2 ELM trained on Gaussian pseudo-replay.
In parallel, covariance-aware EFCIL methods---RDA/SLDA \citep{friedman1989rda,hayes2020slda}, FeCAM \citep{goswami2023fecam}, AdaGauss \citep{rypesc2024adagauss}, and concurrent \LRRGDA{} \citep{rao2026lrrgda} (Woodbury low-rank QDA in raw space $\R^d$)---exploit class-specific covariances but operate in linear feature space with manual shrinkage and plug-in means.
\SWEBP{} unites both paradigms without per-dataset tuning via closed-form shrinkage \citep{ledoit2004well,chen2010oas}, Marchenko--Pastur / BBP spike thresholding \citep{marchenko1967distribution,baik2005bbp}, DGJ precision-KL shrinkage \citep{donoho2018optimal}, Bayesian predictive marginalization \citep{geisser1964posterior}, and Empirical-Bayes Wiener filtering.

\subsection{Preliminaries}
\label{sec:prelim}

\paragraph{Problem Definition.}
Following standard exemplar-free CIL protocols \citep{zhou2024aper,momeni2025anacp}, a model observes a sequence of $T$ tasks $\{\mathcal{T}_1, \dots, \mathcal{T}_T\}$ sequentially, where task $\mathcal{T}_t$ provides labeled training data $\mathcal{D}_t$ spanning a disjoint class set $\mathcal{C}_t$ ($\mathcal{C}_t \cap \mathcal{C}_{t'} = \emptyset$ for $t \neq t'$).
After task $t$, the model has seen $C = \sum_{k=1}^t |\mathcal{C}_k|$ classes with $n_c$ samples in class $c$ ($N = \sum_{c=1}^C n_c$ total) and must classify test inputs across all $C$ classes under three constraints: (1) no task identities are provided at inference time, (2) no raw or synthetic exemplars from past tasks are stored across tasks, and (3) after optional Task-0 FSA, the PTM backbone $\phi_{\mathrm{ptm}}$ remains fixed, mapping each image to an $\ell_2$-normalized embedding $x \in \Sp^{d-1}$ ($d{=}768$ for ViT-B/16).

\paragraph{Random-Feature Lifting and Finite-Sample Discriminant Bias.}
To boost linear separability beyond $\Sp^{d-1}$, multi-head analytic classifiers apply $H$ fixed random GELU projections $\phi_h(x) = \GELU(W_h x) \in \R^D$ with Gaussian $W_h \in \R^{D \times d}$ \citep{mcdonnell2023ranpac,momeni2025anacp}.
In high dimensions ($D \gg n_c$), standard QDA encounters two barriers: (i) empirical class covariances $\hat{\Sigma}_c$ are severely rank-deficient ($n_c \ll D$), so heuristic shrinkage amplifies noise eigenmodes; and (ii) even under a shared precision $S_0$, plugging the empirical mean $\hat{\mu}_c$ into $-\frac{1}{2}\hat{\mu}_c^\top S_0 \hat{\mu}_c$ incurs an expectation overshoot $\E[\hat{\mu}_c^\top S_0 \hat{\mu}_c] = \mu_c^\top S_0 \mu_c + \tr(S_0 \Sigma_c)/n_c$, penalizing low-$n_c$ classes under class imbalance (\texttt{IN-A}, \texttt{IN-R}).
\SWEBP{} resolves both barriers in closed form.

\section{Methodology}
\label{sec:method}

\begin{figure}[t]
    \centering
    \includegraphics[width=0.86\textwidth]{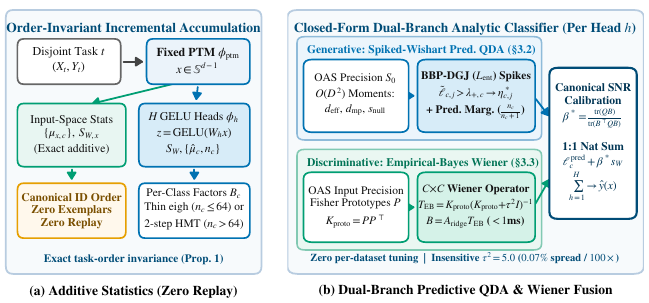}
    \caption{\textbf{Overview of \SWEBP{}.}
    (a) For each disjoint task $(X_t, Y_t)$ through fixed $\phi_{\mathrm{ptm}}$, \SWEBP{} accumulates strictly additive statistics in input space and $H$ GELU heads with canonical class-ID ordering (zero exemplars, zero replay; \cref{sec:method_stats}).
    (b) Per head, \SWEBP{} fuses OAS-whitened BBP-DGJ ($\Lent$) predictive spiked-QDA (\cref{sec:method_qda}) with a $C{\times}C$ Empirical-Bayes prototype Wiener filter (\cref{sec:method_wiener}) calibrated into identical nat units via $\beta^*$.}
    \label{fig:arch}
\end{figure}

Our \SWEBP{} framework employs a single-stage, dual-branch analytic architecture, illustrated in \cref{fig:arch}.
Operating across $H$ fixed random GELU heads $\phi_h(x) = \GELU(W_h x) \in \R^D$, \SWEBP{} requires no synthetic pseudo-replay or multi-stage training.
We drop the head index $h$ below until the final multi-head aggregation in \cref{eq:swebp_unified}.

\subsection{Additive Sufficient Statistics and Classifier Task-Order Invariance}
\label{sec:method_stats}

\begin{assumption}[Disjoint-Task CIL with Fixed Backbone]
\label{assump:disjoint}
Each task $\mathcal{T}_t$ introduces disjoint classes $\mathcal{C}_t$ ($\mathcal{C}_t \cap \mathcal{C}_{t'}=\emptyset$ for $t\neq t'$), so all $n_c$ samples of class $c$ arrive within one task block. Features $x = \phi_{\mathrm{ptm}}(\mathrm{img}) \in \Sp^{d-1}$ come from a fixed backbone $\phi_{\mathrm{ptm}}$ (frozen or Task-0 FSA).
\end{assumption}

Under \cref{assump:disjoint}, \SWEBP{} accumulates strictly additive statistics without storing exemplars (\cref{fig:arch}a).
In input space $\Sp^{d-1}$, it stores class means $\{\mu_{x,c}\}$ and pooled scatter $\SWx = \sum_c \sum_{i\in c}(x_i-\mu_{x,c})(x_i-\mu_{x,c})^\top$.
Per lifted head $\R^D$, it stores counts $\{n_c\}$, means $\{\hat{\mu}_c\}$, pooled scatter $S_W = \sum_c \sum_{i\in c}(z_i-\hat{\mu}_c)(z_i-\hat{\mu}_c)^\top$, and a top-$\rmax$ per-class scatter square-root factor $B_c \in \R^{D \times \rmax}$ of $(n_c-1)^{-1}\tilde{Z}_c^\top\tilde{Z}_c$, where $\tilde{Z}_c$ is the centered feature matrix of class $c$.
When $n_c \le 64$, we extract $B_c$ via exact thin eigendecomposition of $(n_c-1)^{-1}\tilde{Z}_c\tilde{Z}_c^\top$; when $n_c > 64$, we use deterministic 2-step Halko--Martinsson--Tropp (HMT) subspace iteration \citep{halko2011finding} with oversampling $q=\min(n_c,\rmax+6)$, cutting cost from $O(n_c^3 + n_c^2 D)$ to $O(n_c D(\rmax+6))$.
Each sketch $\Omega_c \in \R^{n_c \times q}$ is seeded strictly by canonical class ID ($\mathrm{seed}_h + 31c$), and all class arrays are sorted by canonical ID before solving.

\begin{proposition}[Algebraic Classifier Task-Order Invariance]
\label{prop:order_inv}
Under \cref{assump:disjoint} (fixed $\phi_{\mathrm{ptm}}$ and intra-class sample ordering within each task block), all sufficient statistics, derived parameters, and test predictions of \SWEBP{} are algebraically invariant to any permutation of the task arrival order $(\mathcal{C}_{\pi(1)}, \dots, \mathcal{C}_{\pi(T)})$.
\end{proposition}

\emph{Proof sketch.} Real matrix addition for $\SWx, S_W$ is commutative; class statistics $(\mu_{x,c}, \hat{\mu}_c, n_c, B_c)$ depend only on class $c$'s intact block and class-ID-seeded $\Omega_c$; canonical sorting eliminates index dependence (\cref{app:proof_prop1}). Under Task-0 FSA, $\phi_{\mathrm{ptm}}$ depends on Task~0, so \cref{prop:order_inv} holds for the classifier given fixed $\phi_{\mathrm{ptm}}$ (fp32 rounding $\le 0.017\%$).

\subsection{Spiked-Wishart Predictive QDA in OAS-Shrunk RKHS}
\label{sec:method_qda}

\subsubsection{OAS Shared Precision and $O(D^2)$ Effective Marchenko--Pastur Moments}
With degrees of freedom $\nu = \max(N-C, 1)$, $\SigmaW = S_W/\nu$, and $\bar{\sigma}^2 = \tr(\SigmaW)/D$, we compute the closed-form Oracle Approximating Shrinkage coefficient $\rhoOAS \in [0.005, 0.95]$ \citep{chen2010oas} and shared precision $S_0 = \Sigma_0^{-1}$:
\begin{equation}
\label{eq:oas}
    \rhoOAS = \frac{(1 - 2/D)\tr(\SigmaW^2) + \tr(\SigmaW)^2}{(\nu + 1 - 2/D)\bigl(\tr(\SigmaW^2) - \tr(\SigmaW)^2/D\bigr)},
    \qquad
    \Sigma_0 = (1-\rhoOAS)\SigmaW + \rhoOAS\bar{\sigma}^2 I_D.
\end{equation}
Because $\Sigma_0$ is affine in $\SigmaW$, the whitened pooled covariance satisfies an exact $O(D^2)$ identity requiring no extra $D{\times}D$ multiplication:
\begin{equation}
\label{eq:s0sw}
    S_0 \SigmaW = \frac{1}{1-\rhoOAS}\bigl(I_D - \rhoOAS\bar{\sigma}^2 S_0\bigr),
    \quad
    \deff = \tr(S_0\SigmaW),
    \quad
    d_{\mathrm{eff},2} = \tr\bigl((S_0\SigmaW)^2\bigr).
\end{equation}
Matching the first two spectral moments of $S_0\SigmaW$ yields the effective Marchenko--Pastur dimension $\dmp = \deff^2 / d_{\mathrm{eff},2}$ and null bulk scale $\snull = d_{\mathrm{eff},2} / \deff$, avoiding ambient-$D$ bulk-edge overestimation caused by decaying GELU spectra.

\subsubsection{Whitened BBP-DGJ ($\Lent$) Spiked Covariance and Predictive Marginalization}
We form all whitened per-class Grams $G_c = B_c^\top S_0 B_c \in \R^{\rmax \times \rmax}$ via one batched GEMM $S_0[B_1,\dots,B_C]$, with eigendecomposition $G_c = U_c \diag(\ell_{c,1},\dots,\ell_{c,\rmax}) U_c^\top$.
Normalized eigenvalues $\tilde{\ell}_{c,j} = \ell_{c,j}/\snull$ are thresholded strictly at the BBP phase-transition edge $\lambda_{+,c} = (1+\sqrt{\gamma_c})^2$ where $\gamma_c = \dmp / \max(n_c-1, 1)$ \citep{marchenko1967distribution,baik2005bbp}.
Sub-threshold noise modes collapse cleanly to $\Sigma_0$ ($\eta_{c,j}^*=0$).
For surviving spikes ($\tilde{\ell}_{c,j} > \lambda_{+,c}$), inverting the BBP map gives population strength $\theta_{c,j}$ and squared eigenvector cosine $c_{c,j}^2$, which feed the \textbf{Donoho--Gavish--Johnstone Entropy / Precision-KL ($\Lent$) optimal shrinker} \citep[][Table~2]{donoho2018optimal}:
\begin{equation}
\label{eq:bbp_inv}
    \theta_{c,j} = \tfrac{1}{2}\!\left(\tilde{\ell}_{c,j}{+}1{-}\gamma_c + \sqrt{(\tilde{\ell}_{c,j}{+}1{-}\gamma_c)^2 - 4\tilde{\ell}_{c,j}}\right) - 1,
    \qquad
    c_{c,j}^2 = \frac{1 - \gamma_c/\theta_{c,j}^2}{1 + \gamma_c/\theta_{c,j}},
\end{equation}
with $\eta_{c,j}^* = \frac{\theta_{c,j} c_{c,j}^2}{1 + \theta_{c,j}(1 - c_{c,j}^2)}$.
Here $\Lent(\hat{\Sigma},\Sigma) = \tr(\Sigma^{-1}\hat{\Sigma}) - \log|\Sigma^{-1}\hat{\Sigma}| - p$ equals Stein's loss on the precision matrix $\hat{\Sigma}^{-1}$, matching QDA's precision parameterization while shrinking spikes more conservatively than forward-KL covariance shrinkage to prevent precision over-discounting at high $\gamma_c$.
This defines $\hat{\Sigma}_c = \Sigma_0^{1/2}(I_D + \sum_{j=1}^{r_c}\eta_{c,j}^*\tilde{v}_{c,j}\tilde{v}_{c,j}^\top)\Sigma_0^{1/2}$ ($r_c{\le}\rmax$; $\rmax{=}10$ acts as a global memory cap saturating only at $n_c{=}500$) with orthonormal $\tilde{v}_{c,j} = \ell_{c,j}^{-1/2}\Sigma_0^{-1/2}B_c u_{c,j}$.

To eliminate the finite-sample plug-in bias (\cref{sec:prelim}), we marginalize out the unknown class mean $\mu_c$ under a flat prior \citep{geisser1964posterior} via a moment-matched Gaussian surrogate.

\begin{assumption}[Gaussian Spiked-Wishart Surrogate]
\label{assump:gaussian}
Conditioned on class $c$, lifted test features $z \sim \Ndist(\mu_c, \hat{\Sigma}_c)$ and the empirical mean $\hat{\mu}_c \mid \mu_c \sim \Ndist(\mu_c, \hat{\Sigma}_c/n_c)$ are independent with shrunk-precision effective trace dimension $\tr(S_0\Sigma_c) \approx \deff$.
\end{assumption}

\begin{lemma}[Effective-Dimension Predictive Spiked-QDA Log-Density]
\label{lem:pred_qda}
Under \cref{assump:gaussian} with flat prior on $\mu_c$, the exact $D$-dimensional predictive distribution is $z \mid \hat{\mu}_c, c \sim \Ndist(\hat{\mu}_c, (1+n_c^{-1})\hat{\Sigma}_c)$. Applying Woodbury to $\hat{\Sigma}_c^{-1}$ and substituting effective trace dimension $\deff$ for ambient $D$ in the predictive scale determinant yields (up to class-independent constants):
\begin{equation}
\label{eq:pred_bbp}
\begin{aligned}
    \ell_c^{\mathrm{pred}}(z) \;=\;& \frac{n_c}{n_c+1}\!\left(
        -\tfrac{1}{2} z^\top S_0 z + z^\top S_0 \hat{\mu}_c - \tfrac{1}{2}\hat{\mu}_c^\top S_0 \hat{\mu}_c
        + \tfrac{1}{2}\sum_{j=1}^{r_c} \frac{\eta_{c,j}^*}{1+\eta_{c,j}^*} \ip{w_{c,j}}{z - \hat{\mu}_c}^2
    \right) \\
    & - \tfrac{1}{2}\sum_{j=1}^{r_c} \log(1 + \eta_{c,j}^*) - \frac{\deff}{2}\log\!\left(1 + \frac{1}{n_c}\right),
\end{aligned}
\end{equation}
where $w_{c,j} = \ell_{c,j}^{-1/2} S_0 B_c u_{c,j}$ and the log-determinant carries exact unit Gaussian weight.
\end{lemma}

\emph{Proof sketch.} Since $z-\hat{\mu}_c$ sums independent noise of covariances $\hat{\Sigma}_c$ and $\hat{\Sigma}_c/n_c$, inverting $(1+n_c^{-1})\hat{\Sigma}_c$ scales the quadratic form by $\frac{n_c}{n_c+1}$ and adds $-\frac{1}{2}\sum_j\log(1+\eta_{c,j}^*) - \frac{D}{2}\log(1+n_c^{-1})$; replacing $D$ by $\deff{=}\tr(S_0\SigmaW)$ accounts for the OAS-shrunk effective subspace (\cref{app:proof_lem1}), cancelling the $\deff/n_c$ rare-class bias.

\subsection{Empirical-Bayes Prototype Wiener Projection and Canonical SNR Calibration}
\label{sec:method_wiener}

In low-sample or fine-grained regimes ($n_c \approx 30$), class-level covariance information in lifted space $\R^D$ is scarce, whereas input-space class means $\{\mu_{x,c}\} \subset \Sp^{d-1}$ carry clean inter-class semantic correlations.
To share statistical strength across related classes without stochastic replay, we compute the OAS-shrunk input covariance $\Sigma_{0,x}$ on $\SWx/\nu$ via \cref{eq:oas}, solve $\Sigma_{0,x} W_M^\top = (M_x - \mathbf{1}\bar{\mu}_x^\top)^\top$ directly, and construct normalized Fisher-precision prototypes $P = \normalize(W_M + \mathbf{1}\bar{\mu}_x^\top) \in \R^{C \times d}$ with Gram kernel $\Kproto = PP^\top \in \R^{C \times C}$.

In each lifted head, let $M \in \R^{C \times D}$ stack the class means $\hat{\mu}_c^\top$; reusing $U = S_0 M^\top \in \R^{D \times C}$ and $Q = MU \in \R^{C \times C}$, we apply Woodbury to obtain the class-balanced ridge de-correlation matrix $\Aridge = (I_C + \frac{1}{C}Q)^{-1}$ and place an Empirical-Bayes Gaussian prior with covariance $\Kproto$ and noise variance $\tau^2 I_C$ over class weights, yielding the $<1\mathrm{ms}$ $C{\times}C$ Wiener operator ($\tau^2{=}5.0$ fixed globally):
\begin{equation}
\label{eq:wiener}
    \TEB(\tau^2) \;=\; \Kproto \bigl(\Kproto + \tau^2 I_C\bigr)^{-1},
    \qquad
    B \;=\; \Aridge \TEB(\tau^2).
\end{equation}
To fuse the discriminative Wiener score $s_{\mathrm{W}}(z) = z^\top U B$ with the nat-unit generative log-density $\ell_c^{\mathrm{pred}}(z)$ without a tunable blending weight, we match their canonical Fisher signal-to-noise ratios in closed form.

\begin{proposition}[Exact Canonical Fisher SNR Calibration]
\label{prop:snr}
Under $z \mid c \sim (\hat{\mu}_c, \Sigma_0)$, assuming non-degeneracy ($QB \neq 0$, $\tr(QB) > 0$), the unique positive scalar $\beta^*$ minimizing the covariance-weighted discrepancy $\sum_{c=1}^C \|\beta (U B)_{:,c} - U_{:,c}\|_{\Sigma_0}^2$ between scaled Wiener weights and canonical nat-unit LDA weights $U$ is
\begin{equation}
\label{eq:beta_star}
    \beta^* \;=\; \frac{\tr(Q B)}{\tr(B^\top Q B)}.
\end{equation}
\end{proposition}

\emph{Proof sketch.} Expanding $\tr((\beta UB - U)^\top \Sigma_0 (\beta UB - U))$ via $U^\top \Sigma_0 U = Q$ yields $\beta^2\tr(B^\top QB) - 2\beta\tr(QB) + \tr(Q)$, with $\tr(QB) = \tr((Q\Aridge)^{1/2}\TEB(Q\Aridge)^{1/2}) \ge 0$, minimized at \cref{eq:beta_star} (\cref{app:proof_prop2}).

Summing predictive spiked-QDA (\cref{eq:pred_bbp}) and calibrated Wiener scores (\cref{eq:wiener,eq:beta_star}) 1:1 across all $H$ heads yields the unified single-stage decision rule:
\begin{equation}
\label{eq:swebp_unified}
    \hat{y}(x) \;=\; \argmax_{c \in \{1,\dots,C\}} \; \sum_{h=1}^H \Bigl[ \ell_{h,c}^{\mathrm{pred}}\bigl(\phi_h(x)\bigr) \;+\; \beta_h^*\, \bigl(\phi_h(x)^\top U_h B_h\bigr)_c \Bigr].
\end{equation}

\subsection{Whole Process, Complexity, and Operating Points}
\label{sec:method_whole}

\begin{algorithm}[t]
\caption{\SWEBP{} for Exemplar-Free Class-Incremental Learning}
\label{alg:swebp}
\begin{algorithmic}[1]
\small
\REQUIRE Task stream $\{\mathcal{D}_t\}_{t=1}^T$; fixed $\phi_{\mathrm{ptm}}$; global $(H, D, \rmax, \tau^2{=}5.0)$; fixed head weights $\{W_h\}_{h=1}^H$.
\FOR{$t = 1, \dots, T$}
    \STATE Extract $X_t{=}\phi_{\mathrm{ptm}}(\mathcal{D}_t) \subset \Sp^{d-1}$; accumulate $\SWx, \{\mu_{x,c}\}$, per-head $S_{W,h}, \{\hat{\mu}_{h,c}, n_c\}$, and top-$\rmax$ $B_{h,c}$ (\texttt{eigh} if $n_c{\le}64$, class-seeded 2-step HMT if $n_c{>}64$).
    \STATE Sort seen classes canonically; compute input OAS $\Sigma_{0,x}$ (\cref{eq:oas}), Fisher prototypes $P$, and $\Kproto{=}PP^\top$.
    \FOR{$h = 1, \dots, H$}
        \STATE Compute OAS $S_0{=}\Sigma_0^{-1}$ (\cref{eq:oas}) and $O(D^2)$ moments $(\deff, \dmp, \snull)$ (\cref{eq:s0sw}).
        \STATE Batched $G_c{=}B_c^\top S_0 B_c$; threshold $\tilde{\ell}_{c,j}{>}\lambda_{+,c}$ and compute DGJ $\Lent$ spikes $\eta_{c,j}^*$ (\cref{eq:bbp_inv}).
        \STATE Compute $U{=}S_0M^\top, Q{=}MU, \Aridge, \TEB$ (\cref{eq:wiener}), $\beta^*$ (\cref{eq:beta_star}); fuse $W_{\mathrm{fused},h}, b_{\mathrm{fused},h}$.
    \ENDFOR
\ENDFOR
\STATE \textbf{Inference:} Return $\hat{y}(x)$ by \cref{eq:swebp_unified} (eliding $z^\top S_0 z$ and dropping $S_0$ when all $n_c$ are equal).
\end{algorithmic}
\end{algorithm}

\Cref{alg:swebp} summarizes the complete procedure.
At inference, linear weights fuse into $W_{\mathrm{fused},h}$, quadratic factors fold into $w_{c,j}$, and whenever seen classes share equal counts $n_c$ (e.g., CIFAR-100, Tiny-ImageNet), $-\frac{1}{2}\frac{n_c}{n_c+1}z^\top S_0 z$ is class-independent and elided identically (zero flops; $S_0$ dropped).
Persistent cross-task state totals $H(Dd + D^2 + CD(1+\rmax)) + d^2 + Cd$ fp32 floats.
We evaluate three operating points with fixed $\tau^2{=}5.0$: \textbf{\SWEBP{}} ($H{=}3, D{=}4500, \rmax{=}10$; $98.8\mathrm{M}$ avg / $101.6\mathrm{M}$ max, or $68.5\mathrm{M}$ symmetric-packed), \textbf{\SWEBP{}-5K} ($3, 5000, 8$; $111.8\mathrm{M}$ avg / $114.3\mathrm{M}$ max raw, $76.8\mathrm{M}$ packed), and \textbf{\SWEBP{}-Compact} ($2, 4000, 8$; $52.0\mathrm{M}$ avg / $53.3\mathrm{M}$ max).

\section{Experiments}
\label{sec:exp}

\subsection{Experimental Settings}
\label{sec:exp_settings}

\paragraph{Datasets, Metrics, and Baselines.}
Following standard PTM-CIL protocols \citep{zhou2024aper,momeni2025anacp}, we evaluate six vision datasets---\textbf{CUB-200} \citep{wah2011cub}, \textbf{Stanford Cars} \citep{krause2013cars}, \textbf{ImageNet-R} \citep{hendrycks2021imagenetr}, \textbf{CIFAR-100} \citep{krizhevsky2009cifar}, \textbf{Tiny-ImageNet} \citep{le2015tiny}, and class-imbalanced \textbf{ImageNet-A} \citep{hendrycks2021imageneta}---partitioned into $T{=}10$ disjoint tasks (plus $T{=}5$ splits in \cref{tab:audit_gen}(a)) on \textbf{DINO-v2} \citep{oquab2024dinov2} and \textbf{MoCo-v3} \citep{chen2021mocov3} ViT-B/16 (12 benchmarks).
Let $A_t$ be top-1 accuracy over all classes seen through task $t$ (without task IDs); we report final accuracy $A_{\mathrm{last}}{=}A_T$ and Average Incremental Accuracy $A_{\mathrm{avg}}{=}\frac{1}{T}\sum_{t=1}^T A_t$ \citep{rebuffi2017icarl}, summarizing both the 5-dataset standard suite (\textbf{10-Off.}) and all 12 benchmarks (\textbf{12-Bench}).
Under strictly identical extracted features (unmodified \texttt{data\_loader.py} and \texttt{trainer.py}), we compare \NCM{}, \SLDA{} \citep{hayes2020slda}, \KLDA{} \citep{momeni2025klda}, \GACL{} \citep{zhuang2024gacl}, concurrent \LRRGDA{} \citep{rao2026lrrgda}, and \AnaCP{} \citep{momeni2025anacp} (which already supersedes RanPAC and FeCAM on 10-Off.), plus published Joint PEFT upper bounds \citep{momeni2025anacp}.
Main results (\cref{tab:main}) average 3 seeds ($0, 1, 2$; 36 runs) under \texttt{aper} FSA \citep{zhou2024aper} (full $A_{\mathrm{avg}}$ in \cref{tab:app_avg_acc}); generality, ablations, and systems use seed~0 on one RTX~A6000 (48\,GiB).
All \SWEBP{} hyperparameters ($H, D, \rmax, \tau^2{=}5.0$) are fixed globally. We report \textbf{benchmark-level} paired $t$ and Wilcoxon signed-rank tests ($N{=}10, 12$) as primary, plus \textbf{run-level} tests ($n{=}30, 36$) for seed consistency.

\subsection{Overall Results}
\label{sec:exp_main}

\begin{table}[t]
\centering
\caption{Main 3-seed Last Accuracy (mean$\pm$std, \%) on 10-task exemplar-free CIL under identical \texttt{aper} features. \textbf{Bold}: best analytic CIL; \underline{underline}: second-best. \textbf{10-Off.\ Mean} averages the 5 standard datasets (excluding adversarial OOD ImageNet-A); \textbf{12-Bench Mean} averages all 12 benchmarks. \SWEBP{} ($98.8\mathrm{M}$ avg / $101.6\mathrm{M}$ max persistent) achieves $83.99\%$ on 10-Off.\ ($p_W{=}0.0371$ vs.\ \AnaCP{}; $12/12$ wins vs.\ \LRRGDA{}, $p_t{=}2.6{\times}10^{-5}$). $^\dagger$Joint PEFT upper bounds are from \citet{momeni2025anacp} on the identical codebase and splits.}
\label{tab:main}
\setlength{\tabcolsep}{2.4pt}
\renewcommand{\arraystretch}{1.08}
\resizebox{\textwidth}{!}{%
\begin{tabular}{lcccccccccc}
\toprule
Benchmark & NCM & SLDA & KLDA & GACL & LR-RGDA & AnaCP & \textbf{SW-EBP-C} & \textbf{SW-EBP} & \textbf{SW-EBP-5K} & Joint$^\dagger$ \\
{\scriptsize (10-task, \texttt{aper})} & & & & & {\scriptsize (conc.)} & {\scriptsize (93.8/106.3M)} & {\scriptsize (52.0M)} & {\scriptsize (98.8M)} & {\scriptsize (111.8M)} & {\scriptsize PEFT} \\
\midrule
CUB / MoCo-v3 & 64.87{\tiny$\pm$0.27} & 64.79{\tiny$\pm$0.41} & 64.85{\tiny$\pm$0.16} & 76.12{\tiny$\pm$0.60} & 76.57{\tiny$\pm$0.40} & 78.75{\tiny$\pm$0.21} & 78.37{\tiny$\pm$0.37} & \underline{78.95}{\tiny$\pm$0.61} & \textbf{78.98}{\tiny$\pm$0.37} & 79.24 \\
CUB / DINO-v2 & 86.90{\tiny$\pm$0.45} & 87.00{\tiny$\pm$0.43} & 87.01{\tiny$\pm$0.41} & 87.71{\tiny$\pm$0.22} & 89.50{\tiny$\pm$0.12} & 90.46{\tiny$\pm$0.08} & \underline{90.69}{\tiny$\pm$0.07} & 90.62{\tiny$\pm$0.03} & \textbf{90.74}{\tiny$\pm$0.04} & 89.87 \\
Cars / MoCo-v3 & 36.42{\tiny$\pm$2.54} & 36.28{\tiny$\pm$2.43} & 36.13{\tiny$\pm$2.12} & 71.50{\tiny$\pm$0.79} & 78.10{\tiny$\pm$0.18} & \textbf{79.13}{\tiny$\pm$0.55} & 77.61{\tiny$\pm$0.60} & \underline{78.60}{\tiny$\pm$0.51} & 78.47{\tiny$\pm$0.53} & 81.98 \\
Cars / DINO-v2 & 69.79{\tiny$\pm$0.33} & 73.46{\tiny$\pm$0.23} & 73.67{\tiny$\pm$0.23} & 87.59{\tiny$\pm$0.14} & 89.68{\tiny$\pm$0.24} & 90.54{\tiny$\pm$0.17} & 90.60{\tiny$\pm$0.13} & \underline{90.73}{\tiny$\pm$0.13} & \textbf{90.77}{\tiny$\pm$0.11} & 89.92 \\
IN-A / MoCo-v3 & 25.39{\tiny$\pm$1.12} & 24.95{\tiny$\pm$1.37} & 24.71{\tiny$\pm$1.06} & 30.98{\tiny$\pm$1.15} & 34.08{\tiny$\pm$0.65} & \textbf{36.04}{\tiny$\pm$0.76} & 34.78{\tiny$\pm$0.55} & \underline{35.37}{\tiny$\pm$0.69} & 35.06{\tiny$\pm$0.86} & -- \\
IN-A / DINO-v2 & 73.21{\tiny$\pm$0.53} & 72.94{\tiny$\pm$0.93} & 72.36{\tiny$\pm$0.70} & 61.78{\tiny$\pm$1.25} & 72.79{\tiny$\pm$0.42} & \textbf{75.32}{\tiny$\pm$0.42} & 74.94{\tiny$\pm$0.31} & \textbf{75.32}{\tiny$\pm$0.37} & \underline{75.22}{\tiny$\pm$0.34} & -- \\
IN-R / MoCo-v3 & 53.94{\tiny$\pm$1.08} & 53.95{\tiny$\pm$1.13} & 53.73{\tiny$\pm$1.17} & 65.42{\tiny$\pm$0.70} & 67.92{\tiny$\pm$0.66} & 67.52{\tiny$\pm$0.56} & 67.98{\tiny$\pm$0.35} & \underline{68.28}{\tiny$\pm$0.45} & \textbf{68.47}{\tiny$\pm$0.43} & 73.54 \\
IN-R / DINO-v2 & 81.66{\tiny$\pm$0.06} & 80.76{\tiny$\pm$0.13} & 80.71{\tiny$\pm$0.19} & 85.78{\tiny$\pm$0.40} & 85.37{\tiny$\pm$0.17} & \underline{86.75}{\tiny$\pm$0.26} & 86.67{\tiny$\pm$0.25} & 86.73{\tiny$\pm$0.23} & \textbf{86.83}{\tiny$\pm$0.17} & 88.79 \\
C100 / MoCo-v3 & 67.73{\tiny$\pm$2.16} & 67.64{\tiny$\pm$2.27} & 67.64{\tiny$\pm$2.05} & 83.60{\tiny$\pm$0.41} & 83.27{\tiny$\pm$0.67} & 83.61{\tiny$\pm$0.56} & 84.86{\tiny$\pm$0.43} & \underline{85.11}{\tiny$\pm$0.46} & \textbf{85.24}{\tiny$\pm$0.41} & 87.45 \\
C100 / DINO-v2 & 87.89{\tiny$\pm$0.10} & 87.71{\tiny$\pm$0.09} & 88.09{\tiny$\pm$0.19} & 91.89{\tiny$\pm$0.12} & 91.30{\tiny$\pm$0.21} & 91.95{\tiny$\pm$0.15} & 92.21{\tiny$\pm$0.12} & \underline{92.26}{\tiny$\pm$0.22} & \textbf{92.32}{\tiny$\pm$0.18} & 93.35 \\
TIN / MoCo-v3 & 70.20{\tiny$\pm$0.80} & 70.31{\tiny$\pm$0.85} & 70.20{\tiny$\pm$0.86} & 79.38{\tiny$\pm$0.57} & 79.71{\tiny$\pm$0.56} & 79.45{\tiny$\pm$0.51} & 80.61{\tiny$\pm$0.42} & \underline{80.78}{\tiny$\pm$0.41} & \textbf{80.82}{\tiny$\pm$0.40} & 82.54 \\
TIN / DINO-v2 & 83.60{\tiny$\pm$0.22} & 83.26{\tiny$\pm$0.08} & 83.35{\tiny$\pm$0.12} & 87.41{\tiny$\pm$0.09} & 86.60{\tiny$\pm$0.13} & 87.26{\tiny$\pm$0.07} & 87.79{\tiny$\pm$0.09} & \underline{87.85}{\tiny$\pm$0.13} & \textbf{87.93}{\tiny$\pm$0.14} & 88.81 \\
\midrule
\textbf{12-Bench Mean} & 66.80 & 66.92 & 66.87 & 75.76 & 77.91 & 78.90 & 78.93 & \underline{79.22} & \textbf{79.24} & -- \\
\textbf{10-Off. Mean} {\scriptsize (5-DS)} & 70.30 & 70.52 & 70.54 & 81.64 & 82.80 & 83.54 & 83.74 & \underline{83.99} & \textbf{84.06} & 85.55 \\
10-Off. Mean ($A_{\mathrm{avg}}$) & 78.07 & 78.23 & 78.10 & 86.51 & 87.90 & 88.42 & 88.46 & \underline{88.63} & \textbf{88.66} & -- \\
12-Bench Mean ($A_{\mathrm{avg}}$) & 74.74 & 74.84 & 74.69 & 81.43 & 83.52 & 84.28 & 84.17 & \underline{84.40} & \textbf{84.41} & -- \\
\bottomrule
\end{tabular}}
\end{table}

\begin{figure}[t]
    \centering
    \includegraphics[width=0.84\textwidth]{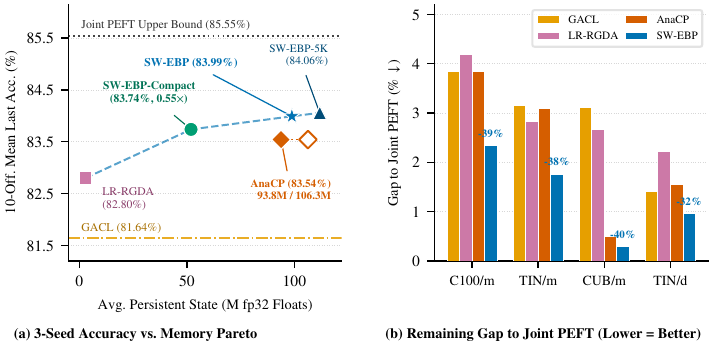}
    \caption{\textbf{3-Seed Accuracy--Memory Pareto and Gap Reduction to Joint PEFT (\texttt{aper}).}
    (a) Mean $A_{\mathrm{last}}$ on 10 standard benchmarks vs.\ avg.\ persistent state (open diamond: \AnaCP{} resident $106.3\mathrm{M}$). \SWEBP{} dominates the frontier, and \SWEBP{}-Compact ($52.0\mathrm{M}$) still exceeds full-sized baselines.
    (b) Remaining gap to Joint PEFT ($\downarrow$); labels show gap closed relative to the \emph{best prior analytic baseline} on each benchmark ($32\text{--}40\%$).}
    \label{fig:pareto}
\end{figure}

\paragraph{Main 3-Seed Benchmark Performance.}
\Cref{tab:main} and \cref{fig:pareto} present the 36 three-seed runs across all 12 benchmarks.
First, \SWEBP{} sets a new state of the art among analytic CIL classifiers: across the 10 standard benchmarks, \SWEBP{} achieves \textbf{$83.99\%$} $A_{\mathrm{last}}$ ($88.63\%$ $A_{\mathrm{avg}}$), beating \NCM{} ($+13.69\%$), \SLDA{} ($+13.47\%$), \KLDA{} ($+13.45\%$), \GACL{} ($+2.35\%$), concurrent \LRRGDA{} ($+1.19\%$), and \AnaCP{} ($+0.45\%$, $8/10$ wins; benchmark-level $N{=}10$: $t{=}2.31, p_t{=}0.0459, p_W{=}0.0371$; run-level $n{=}30$: $24/30, p_W{=}5.05{\times}10^{-4}$).
Across all 12 benchmarks adding adversarial ImageNet-A, \SWEBP{} leads $79.22\%$ vs.\ $78.90\%$ for \AnaCP{} ($+0.32\%$, $8/12$ wins + 1 tie; $N{=}12$: $p_t{=}0.1178, p_W{=}0.1294$; $n{=}36$: $27/36, p_W{=}0.0039$).
Dimension-matched \SWEBP{}-5K reaches \textbf{$84.06\%$} on 10-Off ($9/10$ wins, $p_W{=}0.0273$) and \textbf{$79.24\%$} on 12-Bench, while half-state \SWEBP{}-Compact ($52.0\mathrm{M}$) still exceeds all prior full-sized baselines ($83.74\%$ / $78.93\%$).
Second, \SWEBP{} sweeps concurrent \LRRGDA{} on \textbf{$12/12$ benchmarks and $36/36$ runs (100\%)}, gaining \textbf{$+1.31\%$} ($N{=}12$: $t{=}6.90, p_t{=}2.6{\times}10^{-5}, p_W{=}0.0005$; $n{=}36$: $p_W{=}2.91{\times}10^{-11}$).
Third, \SWEBP{} closes $32\text{--}40\%$ of the remaining gap to Joint PEFT relative to the best prior analytic baseline on rich benchmarks (\cref{fig:pareto}b: \texttt{C100/m} $-39\%$, \texttt{TIN/m} $-38\%$, \texttt{CUB/m} $-40\%$, \texttt{TIN/d} $-32\%$; $38\text{--}43\%$ vs.\ \AnaCP{}), while low-$n_c$ MoCo-v3 (\texttt{Cars/m} $-0.53\%$, \texttt{IN-A/m} $-0.67\%$) reflects BBP rank sparsity.

\begin{table}[t]
\centering
\caption{\textbf{Left (a):} Generality across LoRA FSA (\texttt{slca++}), frozen backbones (\texttt{none}), and $T{=}5$ splits (seed~0, $A_{\mathrm{last}}$ \%; deltas vs.\ \AnaCP{}; exact means of \cref{tab:app_generality}). \textbf{Right (b):} Fairness audit vs.\ 27-config test-oracle \LRRGDA{} ($\rmax{\in}\{8,16,32\}{\times}\alpha{\in}\{0.3,0.5,0.7\}{\times}\lambda{\in}\{0.01,0.05,0.1\}$, seed~0, overall test acc.\ \% across all columns).}
\label{tab:audit_gen}
\setlength{\tabcolsep}{3.0pt}
\renewcommand{\arraystretch}{1.05}
\resizebox{\textwidth}{!}{%
\begin{tabular}{lccccc@{\hspace{10pt}}lcccc}
\toprule
\multicolumn{6}{c}{\textbf{(a) FSA Regime Generality \& $T{=}5$ Splits}} & \multicolumn{5}{c}{\textbf{(b) \LRRGDA{} 27-Config Oracle Audit}} \\
\cmidrule(lr){1-6}\cmidrule(lr){7-11}
Regime / Split & GACL & LR-RGDA & AnaCP & \textbf{SW-EBP-C} & \textbf{SW-EBP} & Benchmark & Default & Oracle (27) & \textbf{\SWEBP{}} & $\Delta$ \\
\midrule
\texttt{slca++} (6 bench.) & 81.51 & 82.03 & 82.87 & 83.31 & \textbf{83.53} {\scriptsize (+0.66)} & CUB / m & 76.03 & 76.46 & \textbf{78.14} & \textbf{+1.68} \\
\texttt{none} DINO-v2 (4) & 85.59 & 86.68 & 88.06 & 88.15 & \textbf{88.39} {\scriptsize (+0.33)} & C100 / m & 84.13 & 85.17 & \textbf{85.75} & \textbf{+0.58} \\
\texttt{none} All (8) & 76.20 & 78.36 & 80.28 & 80.01 & \textbf{80.44} {\scriptsize (+0.16)} & TIN / m & 80.46 & 80.74 & \textbf{81.29} & \textbf{+0.55} \\
$T{=}5$ \texttt{aper} (3) & 81.47 & 81.95 & 81.85 & 82.62 & \textbf{82.87} {\scriptsize (+1.02)} & IN-R / m & 69.14 & \textbf{69.47} & 69.15 & $-0.32$ \\
\bottomrule
\end{tabular}}
\end{table}

\paragraph{FSA Generality, Task Splits, and Baseline Fairness.}
\Cref{tab:audit_gen}(a) verifies transfer across representation regimes (per-benchmark breakdown in \cref{tab:app_generality}): under LoRA FSA (\texttt{slca++}; \citealp{zhang2026slcapp}), \SWEBP{} wins \textbf{$6/6$ benchmarks} ($+0.66\%$ over \AnaCP{}, $+1.50\%$ over \LRRGDA{}) and \SWEBP{}-Compact still leads all baselines ($+0.44\%$); on completely frozen backbones (\texttt{none}), \SWEBP{} wins \textbf{$4/4$ DINO-v2} ($+0.33\%$) and leads the 8-benchmark mean ($80.44\%$, with $+1.70\%$ on \texttt{C100/m} and $-1.62\%$ on frozen \texttt{Cars/m}); on $T{=}5$ splits, \SWEBP{} wins $3/3$ benchmarks ($+0.50\text{--}1.30\%$).
\Cref{tab:audit_gen}(b) confirms our gains over \LRRGDA{} hold even against an unrealizable 27-config test-set oracle: untuned \SWEBP{} beats oracle \LRRGDA{} on $3/4$ MoCo-v3 benchmarks ($+0.55\text{--}1.68\%$), trails by only $-0.32\%$ on overall \texttt{IN-R/m}, and exceeds \LRRGDA{} by $+0.96\text{--}2.53\%$ on all DINO-v2 benchmarks (\cref{tab:main}).

\subsection{Analysis and Ablation Study}
\label{sec:exp_abl}

\begin{figure}[t]
    \centering
    \includegraphics[width=0.79\textwidth]{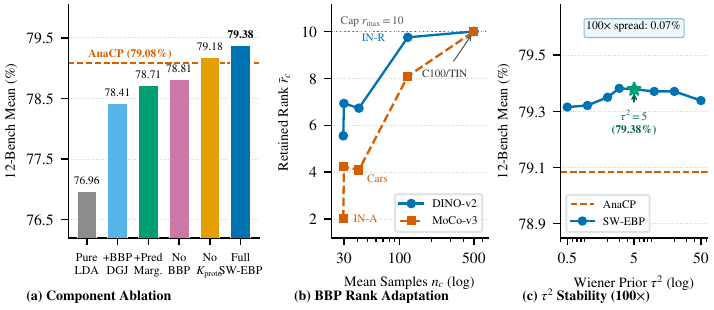}
    \caption{\textbf{Ablation Study and Mechanistic Diagnostics across 12 Benchmarks (seed 0).}
    (a) Progressive ablation (\cref{tab:app_ablation}): Pure LDA ($76.96\%$) $\to$ $+$BBP-DGJ ($78.41\%$) $\to$ $+$Pred.\ Marg.\ ($78.71\%$; $+1.65\%$ \texttt{IN-A/m}, $+1.13\%$ \texttt{IN-A/d}) $\to$ Full \SWEBP{} ($79.38\%$); removing BBP loses $-0.57\%$, removing $\Kproto$ loses $-0.20\%$.
    (b) Retained BBP rank $\bar{r}_c$ adapts monotonically from $2.03/10$ (\texttt{IN-A/m}) to cap $\rmax{=}10$ (\texttt{C100}/\texttt{TIN}).
    (c) Across a $100\times$ sweep $\tau^2 \in [0.5, 50]$, 12-bench mean varies by only $0.07\%$.}
    \label{fig:diagnostics}
\end{figure}

\paragraph{Component Ablation, BBP Rank Adaptation, and $\tau^2$ Stability.}
\Cref{fig:diagnostics} dissects each module across all 12 benchmarks (seed~0; \cref{tab:app_ablation,tab:app_bbp_ranks}):
(1)~BBP-DGJ ($\Lent$) adds $+1.45\%$ over OAS LDA ($76.96\%$; $+1.5\text{--}4.1\%$ on \texttt{C100}/\texttt{TIN}/\texttt{IN-R}); predictive marginalization adds $+0.30\%$ overall ($+1.65\%$ \texttt{IN-A/m}, $+1.13\%$ \texttt{IN-A/d}); and canonical-SNR Wiener adds $+0.67\%$ to $79.38\%$ ($+2.42\%$ over LDA), while ablating BBP drops $-0.57\%$ and removing $\Kproto$ drops $-0.20\%$ (\cref{fig:diagnostics}a).
(2)~The edge $\lambda_{+,c}$ automatically scales retained rank $\bar{r}_c$ from $2.03/10$ (\texttt{IN-A/m}) and $4.09/10$ (\texttt{Cars/m}) to $6.93/10$ (\texttt{CUB/d}) and $10.00/10$ (\texttt{C100}/\texttt{TIN}; \cref{fig:diagnostics}b), reverting smoothly to predictive LDA on noisy low-$n_c$ features.
(3)~Canonical SNR calibration keeps $\tau^2$ nearly invariant: a $100\times$ sweep ($\tau^2 \in [0.5, 50]$) spans just $0.07\%$ (\cref{fig:diagnostics}c).

\begin{figure}[tb]
    \centering
    \includegraphics[width=0.79\textwidth]{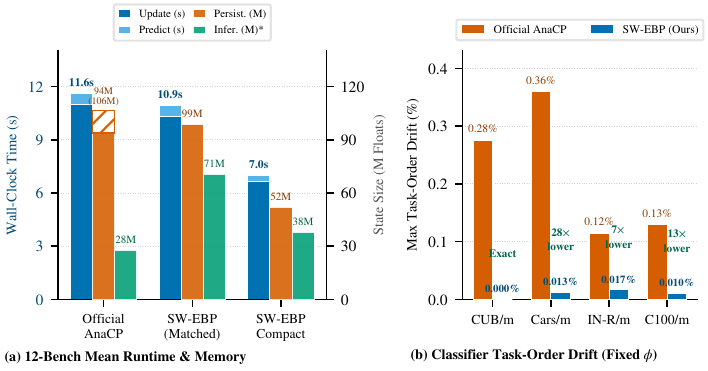}
    \caption{\textbf{Systems Efficiency and Task-Order Invariance (seed 0).}
    (a) 12-bench mean runtime (2-step HMT for $n_c>64$; $79.39\%$ vs.\ $79.38\%$ \texttt{eigh}) and state: \SWEBP{} ($10.93\mathrm{s}$, $98.8\mathrm{M}$ pers.) runs faster than \AnaCP{} ($11.61\mathrm{s}$, $93.8\mathrm{M}$ pers.\ / $106.3\mathrm{M}$ res.\ hatched, $27.8\mathrm{M}$ infer.); \SWEBP{}-Compact ($6.98\mathrm{s}$, $52.0\mathrm{M}$) is $1.66\times$ faster at $0.55\times$ persistent state ($^*$active BBP spikes + $S_0$ when $n_c$ varies).
    (b) Max drift over 3 permutations on fixed \texttt{aper} features: \SWEBP{} cuts drift $7\times\text{--}28\times$ ($\le 0.017\%$, exact $0.000\%$ on \texttt{CUB/m}) vs.\ $0.12\text{--}0.36\%$ for \AnaCP{}.}
    \label{fig:systems}
\end{figure}

\paragraph{Systems Efficiency and Task-Order Invariance.}
With 2-step HMT ($n_c > 64$, $79.39\%$ vs.\ $79.38\%$ exact \texttt{eigh}), \SWEBP{} runs faster than \AnaCP{} ($10.93\mathrm{s}$ vs.\ $11.61\mathrm{s}$) at comparable persistent state ($98.8\mathrm{M}$ vs.\ $93.8\mathrm{M}$ pers.\ / $106.3\mathrm{M}$ res.; deployment drops $S_W$ to $70.6\mathrm{M}$ avg and $25.2\mathrm{M}$ on CIFAR-100, below \AnaCP{}'s $27.8\mathrm{M}$), while \SWEBP{}-Compact runs $1.66\times$ faster ($6.98\mathrm{s}$) at $0.55\times$ persistent state (\cref{fig:systems}a).
Over 3 task permutations on fixed \texttt{aper} features (\cref{fig:systems}b), \SWEBP{} cuts drift $7\times\text{--}28\times$ to fp32 rounding ($\le 0.017\%$, exact $0.000\%$ on \texttt{CUB/m}), confirming \cref{prop:order_inv}.

\section{Conclusion}
\label{sec:conclusion}

We proposed \SWEBP{}, a single-stage, replay-free analytic classifier for exemplar-free CIL with pre-trained Vision Transformers.
In an OAS-shrunk random-feature space, \SWEBP{} fuses RMT BBP-DGJ ($\Lent$) spiked-QDA and effective-dimension predictive marginalization with a deterministic $C{\times}C$ Empirical-Bayes prototype Wiener filter calibrated via exact canonical Fisher SNR matching.
Across 12 benchmarks (3 seeds, 36 runs) and multiple FSA regimes, \SWEBP{} outperforms prior analytic CIL methods at faster runtime, guarantees exact classifier task-order invariance ($\le 0.017\%$ drift), and yields a half-state variant exceeding full baselines.

\paragraph{Limitations.}
Three boundaries define our scope:
(1)~on fine-grained low-$n_c$ MoCo-v3 (\texttt{Cars/m} $-0.53\%$, \texttt{IN-A/m} $-0.67\%$, frozen \texttt{Cars/m} $-1.62\%$), weak embeddings yield only $\bar{r}_c{\approx}2\text{--}4$ BBP spikes;
(2)~freezing $\phi_{\mathrm{ptm}}$ after Task-0 FSA leaves a gap to joint PEFT under severe domain shift; and
(3)~disjoint-task CIL (\cref{assump:disjoint}) extracts $B_c$ once per class.
Continual representation adaptation and streaming subspace updates for overlapping classes are promising next steps (broader impacts in \cref{app:repro}).

\bibliographystyle{plainnat}
\bibliography{references}

\newpage
\appendix
\section{Complete Mathematical Proofs}
\label{app:proofs}

\subsection{Proof of \cref{prop:order_inv} (Algebraic Classifier Task-Order Invariance)}
\label{app:proof_prop1}

\begin{proof}
Let $\pi$ be any permutation of $\{1,\dots,T\}$ specifying task arrival order $(\mathcal{C}_{\pi(1)}, \dots, \mathcal{C}_{\pi(T)})$ under \cref{assump:disjoint}.
Because $\phi_{\mathrm{ptm}}$ is fixed and tasks are class-disjoint, each class $c \in \bigcup_{t=1}^T \mathcal{C}_t$ appears in exactly one task block with identical feature matrix $X_c \in \R^{n_c \times d}$ and head projection $Z_c = \GELU(X_c W_h^\top) \in \R^{n_c \times D}$ (since $W_h$ is generated solely from head seed $\mathrm{seed} + 1000 h$).
Therefore:
\begin{enumerate}[leftmargin=1.4em,itemsep=1pt,topsep=1pt]
    \item Class-level means $\mu_{x,c}$, $\hat{\mu}_c$, and counts $n_c$ depend solely on class $c$'s intact sample block.
    \item Pooled scatters $\SWx = \sum_{t=1}^T \sum_{c \in \mathcal{C}_{\pi(t)}} \tilde{X}_c^\top \tilde{X}_c$ and $S_W = \sum_{t=1}^T \sum_{c \in \mathcal{C}_{\pi(t)}} \tilde{Z}_c^\top \tilde{Z}_c$ are finite sums of symmetric matrices; by commutativity and associativity of exact real matrix addition, $\SWx$ and $S_W$ are invariant to $\pi$.
    \item Per-class scatter factors $B_c$ are computed either by exact eigendecomposition of $(n_c-1)^{-1}\tilde{Z}_c \tilde{Z}_c^\top$ ($n_c \le 64$) or by 2-step HMT subspace iteration ($n_c > 64$) with Gaussian sketch $\Omega_c$ seeded strictly by $\mathrm{seed}_h + 31 c$ (independent of task index $\pi^{-1}(t)$), so $B_c$ is invariant to $\pi$.
    \item Before solving for $S_{0,x}, \Kproto, S_0, \{G_c\}, U, Q, \Aridge, \TEB, \beta^*$, all class-indexed arrays are stacked in ascending canonical class-ID order (\texttt{sorted(class\_means.keys())}).
\end{enumerate}
Hence every intermediate matrix and test-time class score in \cref{eq:swebp_unified} is algebraically identical under any permutation $\pi$.
\end{proof}

\subsection{Proof of \cref{lem:pred_qda} (Effective-Dimension Predictive Spiked-QDA Log-Density)}
\label{app:proof_lem1}

\begin{proof}
Under \cref{assump:gaussian}, given $\mu_c$, the test feature $z \sim \Ndist(\mu_c, \hat{\Sigma}_c)$ and the empirical mean $\hat{\mu}_c \sim \Ndist(\mu_c, \hat{\Sigma}_c / n_c)$ are independent.
Under a flat improper prior $p(\mu_c) \propto 1$ \citep{geisser1964posterior}, the posterior over the unknown mean is $\mu_c \mid \hat{\mu}_c, c \sim \Ndist(\hat{\mu}_c, \hat{\Sigma}_c / n_c)$.
Marginalizing $\mu_c$ yields the exact Gaussian posterior predictive distribution:
\begin{equation*}
    p(z \mid \hat{\mu}_c, c)
    \;=\; \int \Ndist(z \mid \mu_c, \hat{\Sigma}_c)\,\Ndist(\mu_c \mid \hat{\mu}_c, \hat{\Sigma}_c / n_c)\,d\mu_c
    \;=\; \Ndist\!\left(z \;\middle|\; \hat{\mu}_c,\; \left(1 + \frac{1}{n_c}\right)\hat{\Sigma}_c\right).
\end{equation*}
Taking the log-density and dropping the class-independent constant $-\frac{D}{2}\log(2\pi) - \frac{1}{2}\log|\Sigma_0|$ gives the exact $D$-dimensional predictive log-density:
\begin{equation}
\label{eq:app_pred_raw}
    \log p(z \mid \hat{\mu}_c, c) \;=\; -\frac{1}{2}\frac{n_c}{n_c + 1} (z - \hat{\mu}_c)^\top \hat{\Sigma}_c^{-1} (z - \hat{\mu}_c)
    - \frac{1}{2}\log\frac{|\hat{\Sigma}_c|}{|\Sigma_0|}
    - \frac{D}{2}\log\!\left(1 + \frac{1}{n_c}\right).
\end{equation}
Now recall the spiked covariance $\hat{\Sigma}_c = \Sigma_0^{1/2}\bigl(I_D + \sum_{j=1}^{r_c} \eta_{c,j}^* \tilde{v}_{c,j}\tilde{v}_{c,j}^\top\bigr)\Sigma_0^{1/2}$, where $\tilde{v}_{c,j} = \ell_{c,j}^{-1/2} \Sigma_0^{-1/2} B_c u_{c,j}$ satisfy
\begin{equation*}
    \tilde{v}_{c,j}^\top \tilde{v}_{c,k}
    \;=\; (\ell_{c,j}\ell_{c,k})^{-1/2} u_{c,j}^\top (B_c^\top S_0 B_c) u_{c,k}
    \;=\; (\ell_{c,j}\ell_{c,k})^{-1/2} u_{c,j}^\top G_c u_{c,k}
    \;=\; \delta_{jk}.
\end{equation*}
Because $\{\tilde{v}_{c,j}\}_{j=1}^{r_c}$ are orthonormal, the matrix determinant lemma gives
\begin{equation*}
    \log\frac{|\hat{\Sigma}_c|}{|\Sigma_0|} \;=\; \log\!\left|I_D + \sum_{j=1}^{r_c} \eta_{c,j}^* \tilde{v}_{c,j}\tilde{v}_{c,j}^\top\right| \;=\; \sum_{j=1}^{r_c} \log(1 + \eta_{c,j}^*),
\end{equation*}
and the Woodbury matrix identity yields the exact precision inverse:
\begin{equation*}
    \hat{\Sigma}_c^{-1}
    \;=\; \Sigma_0^{-1/2}\left(I_D - \sum_{j=1}^{r_c} \frac{\eta_{c,j}^*}{1 + \eta_{c,j}^*} \tilde{v}_{c,j}\tilde{v}_{c,j}^\top\right)\Sigma_0^{-1/2}
    \;=\; S_0 - \sum_{j=1}^{r_c} \frac{\eta_{c,j}^*}{1 + \eta_{c,j}^*} w_{c,j} w_{c,j}^\top,
\end{equation*}
where $w_{c,j} = \Sigma_0^{-1/2} \tilde{v}_{c,j} = \ell_{c,j}^{-1/2} S_0 B_c u_{c,j}$.
Finally, under OAS-shrunk precision $S_0$, the whitened class variance $\E[(z-\hat{\mu}_c)^\top S_0 (z-\hat{\mu}_c)] = (1 + n_c^{-1})\tr(S_0 \Sigma_c) \approx (1 + n_c^{-1})\deff$ concentrates inside an effective $\deff$-dimensional subspace ($\deff = \tr(S_0 \SigmaW) \ll D$), while the remaining $D - \deff$ shrunk null directions carry only the class-independent isotropic floor $\rhoOAS\bar{\sigma}^2$ and do not scale with $1 + n_c^{-1}$.
Replacing the unshrunk ambient factor $D$ in \cref{eq:app_pred_raw} by this moment-matched effective dimension $\deff$ yields $-\frac{\deff}{2}\log(1 + n_c^{-1})$, establishing \cref{eq:pred_bbp}.
\end{proof}

\subsection{Proof of \cref{prop:snr} (Canonical Fisher SNR Trace Calibration)}
\label{app:proof_prop2}

\begin{proof}
Let $U = S_0 M^\top \in \R^{D \times C}$ denote the canonical Gaussian LDA weight matrix (so column $u_c = S_0 \hat{\mu}_c$ defines the nat-unit linear score $(s_{\mathrm{gen}}(z))_c = z^\top u_c$) and let $W_{\mathrm{W}} = U B \in \R^{D \times C}$ denote the Empirical-Bayes Wiener weight matrix.
Under the shared-covariance Gaussian surrogate $z \mid y{=}c \sim \Ndist(\hat{\mu}_c, \Sigma_0)$, the inner product between any two linear discriminant vectors $a, b \in \R^D$ weighted by the data covariance $\Sigma_0$ is $\langle a, b \rangle_{\Sigma_0} = a^\top \Sigma_0 b$, which equals the within-class covariance of the linear scores $z^\top a$ and $z^\top b$.
Minimizing the sum of squared covariance-weighted discrepancies between scaled Wiener directions $\beta W_{\mathrm{W}}$ and canonical nat-unit LDA directions $U$ across all $C$ classes gives:
\begin{equation*}
    J(\beta) \;=\; \sum_{c=1}^C \norm{\beta (U B)_{:,c} - U_{:,c}}_{\Sigma_0}^2
    \;=\; \tr\!\Bigl( (\beta U B - U)^\top \Sigma_0 (\beta U B - U) \Bigr).
\end{equation*}
Since $U^\top \Sigma_0 U = (M S_0) \Sigma_0 (S_0 M^\top) = M S_0 M^\top = Q$, expanding $J(\beta)$ yields
\begin{equation*}
    J(\beta) \;=\; \beta^2 \tr(B^\top Q B) - 2\beta \tr(Q B) + \tr(Q).
\end{equation*}
Since $Q \succeq 0$ and $\Aridge = (I_C + \frac{1}{C}Q)^{-1}$ commutes with $Q$, the product $Q\Aridge \succeq 0$ is symmetric positive semidefinite; likewise $\TEB(\tau^2) = \Kproto(\Kproto+\tau^2 I_C)^{-1} \succeq 0$. Therefore $\tr(QB) = \tr(Q\Aridge\TEB) = \tr((Q\Aridge)^{1/2}\TEB(Q\Aridge)^{1/2}) \ge 0$, which is strictly positive whenever $\mathrm{range}(Q)$ is not orthogonal to $\mathrm{range}(\Kproto)$. Moreover, $QB \neq 0 \implies Q^{1/2}B \neq 0 \implies \tr(B^\top QB) = \|Q^{1/2}B\|_F^2 > 0$. Under the non-degeneracy assumption $QB \neq 0$ and $\tr(QB)>0$, $J(\beta)$ is strictly convex in $\beta$, and setting $J'(\beta^*) = 0$ gives the unique positive global minimizer
\begin{equation*}
    \beta^* \;=\; \frac{\tr(Q B)}{\tr(B^\top Q B)}.
\end{equation*}
Equivalently, $\beta^*$ aligns the aggregate expected prototype signal $\sum_c \E_{z|c}[\beta^* s_{\mathrm{W}}(z)_c] = \beta^* \tr(Q B)$ to the aggregate within-class score variance $\sum_c \mathrm{Var}_{z|c}[\beta^* s_{\mathrm{W}}(z)_c] = (\beta^*)^2 \tr(B^\top Q B)$, matching the exact canonical Fisher identity $\E_{z|c}[s_{\mathrm{gen}}(z)_c] = \mathrm{Var}_{z|c}[s_{\mathrm{gen}}(z)_c] = Q_{cc}$ in nat units.
\end{proof}

\subsection{BBP Root Inversion and DGJ Entropy / Precision-KL ($\Lent$) Shrinker}
\label{app:proof_dgj}

Under the spiked covariance model $\Sigma = I_p + \sum_{j=1}^r \theta_j v_j v_j^\top$ with aspect ratio $\gamma = p / n$, \citet{baik2005bbp} show that an empirical eigenvalue $\tilde{\ell}_j$ detaches from the Marchenko--Pastur upper edge $\lambda_+ = (1+\sqrt{\gamma})^2$ if and only if $\theta_j > \sqrt{\gamma}$, converging almost surely to $\tilde{\ell}_j = (1 + \theta_j)(1 + \gamma/\theta_j)$.
Solving $\theta_j^2 - (\tilde{\ell}_j - 1 - \gamma)\theta_j + \gamma = 0$ for the larger root yields \cref{eq:bbp_inv}:
\begin{equation*}
    \theta_j \;=\; \frac{(\tilde{\ell}_j + 1 - \gamma) + \sqrt{(\tilde{\ell}_j + 1 - \gamma)^2 - 4\tilde{\ell}_j}}{2} - 1,
\end{equation*}
and the asymptotic squared cosine between the empirical and population eigenvectors is $c_j^2 = (1 - \gamma/\theta_j^2)/(1 + \gamma/\theta_j)$ \citep{donoho2018optimal}.
For any orthogonally equivariant estimator $\hat{\Sigma} = I_p + \sum_{j=1}^r \eta_j \hat{v}_j \hat{v}_j^\top$, minimizing the asymptotic Entropy / Precision-KL loss $\Lent(\hat{\Sigma}, \Sigma) = \tr(\Sigma^{-1}\hat{\Sigma}) - \log|\Sigma^{-1}\hat{\Sigma}| - p = 2\,\mathrm{KL}(\Ndist(0,\hat{\Sigma})\|\Ndist(0,\Sigma))$ (i.e., Stein's loss on the precision matrix $\hat{\Sigma}^{-1}$) yields \citep[][Theorem~1 \& Table~2]{donoho2018optimal}:
\begin{equation*}
    1 + \eta_j^* \;=\; \frac{1}{\frac{c_j^2}{1+\theta_j} + (1 - c_j^2)} \;=\; \frac{1 + \theta_j}{1 + \theta_j(1 - c_j^2)}
    \quad\Longrightarrow\quad
    \eta_j^* \;=\; \frac{\theta_j c_j^2}{1 + \theta_j(1 - c_j^2)},
\end{equation*}
which gives the optimal shrinker in \cref{sec:method_qda}. Notice that $\eta_j^* \in (0, \theta_j c_j^2]$ smoothly vanishes as $\tilde{\ell}_j \downarrow \lambda_+$ (where $c_j^2 \downarrow 0$), ensuring continuous transition to shared OAS precision at the phase boundary.

\section{Complete Supplementary Experimental Tables}
\label{app:tables}

This section provides all per-benchmark tables supporting \cref{sec:exp}:
\cref{tab:app_avg_acc} reports full 3-seed Average Incremental Accuracy ($A_{\mathrm{avg}}$);
\cref{tab:app_ablation} reports the full 12-benchmark component ablation;
\cref{tab:app_generality} details per-benchmark generality across \texttt{slca++}, \texttt{none}, and $T{=}5$;
and \cref{tab:app_bbp_ranks} lists retained BBP spike ranks $\bar{r}_c$ and exact persistent vs.\ active-inference memory per benchmark.

\begin{table}[t]
\centering
\caption{Full 12-benchmark Average Incremental Accuracy ($A_{\mathrm{avg}}$, mean$\pm$std over 3 seeds, \%) under identical \texttt{aper} features.}
\label{tab:app_avg_acc}
\setlength{\tabcolsep}{2.4pt}
\renewcommand{\arraystretch}{1.08}
\resizebox{\textwidth}{!}{%
\begin{tabular}{lccccccccc}
\toprule
Benchmark & NCM & SLDA & KLDA & GACL & LR-RGDA & AnaCP & \textbf{SW-EBP-C} & \textbf{SW-EBP} & \textbf{SW-EBP-5K} \\
\midrule
CUB / MoCo-v3 & 73.67{\tiny$\pm$1.32} & 73.65{\tiny$\pm$1.23} & 73.53{\tiny$\pm$1.03} & 82.68{\tiny$\pm$0.81} & 82.98{\tiny$\pm$0.84} & 84.20{\tiny$\pm$0.68} & 84.05{\tiny$\pm$0.64} & \underline{84.30}{\tiny$\pm$0.69} & \textbf{84.32}{\tiny$\pm$0.64} \\
CUB / DINO-v2 & 91.22{\tiny$\pm$0.41} & 91.36{\tiny$\pm$0.41} & 91.28{\tiny$\pm$0.47} & 90.38{\tiny$\pm$0.67} & 93.10{\tiny$\pm$0.36} & 93.75{\tiny$\pm$0.39} & \underline{93.84}{\tiny$\pm$0.33} & 93.83{\tiny$\pm$0.34} & \textbf{93.86}{\tiny$\pm$0.37} \\
Cars / MoCo-v3 & 49.04{\tiny$\pm$3.34} & 48.98{\tiny$\pm$3.22} & 48.80{\tiny$\pm$2.81} & 80.21{\tiny$\pm$1.02} & \textbf{84.87}{\tiny$\pm$0.57} & \underline{84.80}{\tiny$\pm$0.74} & 83.77{\tiny$\pm$0.69} & 84.41{\tiny$\pm$0.69} & 84.42{\tiny$\pm$0.68} \\
Cars / DINO-v2 & 79.22{\tiny$\pm$0.77} & 82.14{\tiny$\pm$0.88} & 81.49{\tiny$\pm$0.77} & 88.54{\tiny$\pm$0.85} & 93.65{\tiny$\pm$0.54} & 94.05{\tiny$\pm$0.61} & 94.10{\tiny$\pm$0.65} & \textbf{94.19}{\tiny$\pm$0.60} & \underline{94.18}{\tiny$\pm$0.60} \\
IN-A / MoCo-v3 & 36.39{\tiny$\pm$2.27} & 36.29{\tiny$\pm$2.29} & 36.31{\tiny$\pm$2.52} & 41.72{\tiny$\pm$2.45} & 44.39{\tiny$\pm$2.58} & \textbf{46.44}{\tiny$\pm$1.60} & 44.83{\tiny$\pm$2.32} & \underline{45.62}{\tiny$\pm$2.05} & 45.55{\tiny$\pm$2.16} \\
IN-A / DINO-v2 & 79.77{\tiny$\pm$1.54} & 79.48{\tiny$\pm$1.86} & 78.98{\tiny$\pm$1.91} & 70.41{\tiny$\pm$1.72} & 78.82{\tiny$\pm$1.66} & 80.63{\tiny$\pm$1.84} & 80.57{\tiny$\pm$1.49} & \underline{80.79}{\tiny$\pm$1.39} & \textbf{80.83}{\tiny$\pm$1.28} \\
IN-R / MoCo-v3 & 63.97{\tiny$\pm$0.59} & 64.01{\tiny$\pm$0.56} & 63.81{\tiny$\pm$0.60} & 73.09{\tiny$\pm$0.39} & 74.64{\tiny$\pm$0.37} & 74.72{\tiny$\pm$0.37} & \underline{74.76}{\tiny$\pm$0.28} & \textbf{74.99}{\tiny$\pm$0.31} & \textbf{74.99}{\tiny$\pm$0.33} \\
IN-R / DINO-v2 & 86.91{\tiny$\pm$0.16} & 85.94{\tiny$\pm$0.20} & 85.82{\tiny$\pm$0.27} & 88.29{\tiny$\pm$0.58} & 89.62{\tiny$\pm$0.25} & \textbf{90.53}{\tiny$\pm$0.22} & 90.32{\tiny$\pm$0.25} & 90.43{\tiny$\pm$0.26} & \underline{90.49}{\tiny$\pm$0.17} \\
C100 / MoCo-v3 & 77.53{\tiny$\pm$1.71} & 77.62{\tiny$\pm$1.75} & 77.66{\tiny$\pm$1.66} & 89.78{\tiny$\pm$0.11} & 89.39{\tiny$\pm$0.53} & 89.84{\tiny$\pm$0.22} & 90.51{\tiny$\pm$0.12} & \underline{90.70}{\tiny$\pm$0.17} & \textbf{90.73}{\tiny$\pm$0.14} \\
C100 / DINO-v2 & 92.48{\tiny$\pm$0.28} & 92.33{\tiny$\pm$0.21} & 92.48{\tiny$\pm$0.16} & 95.09{\tiny$\pm$0.17} & 94.68{\tiny$\pm$0.07} & 95.28{\tiny$\pm$0.13} & 95.40{\tiny$\pm$0.09} & \underline{95.43}{\tiny$\pm$0.05} & \textbf{95.44}{\tiny$\pm$0.07} \\
TIN / MoCo-v3 & 78.05{\tiny$\pm$0.99} & 78.19{\tiny$\pm$0.98} & 78.16{\tiny$\pm$1.08} & 85.48{\tiny$\pm$0.52} & 85.25{\tiny$\pm$0.87} & 85.47{\tiny$\pm$0.56} & 86.07{\tiny$\pm$0.58} & \underline{86.22}{\tiny$\pm$0.60} & \textbf{86.25}{\tiny$\pm$0.58} \\
TIN / DINO-v2 & 88.57{\tiny$\pm$0.68} & 88.04{\tiny$\pm$0.57} & 87.98{\tiny$\pm$0.66} & 91.52{\tiny$\pm$0.34} & 90.79{\tiny$\pm$0.41} & 91.60{\tiny$\pm$0.45} & 91.77{\tiny$\pm$0.40} & \underline{91.82}{\tiny$\pm$0.34} & \textbf{91.89}{\tiny$\pm$0.34} \\
\midrule
\textbf{12-Bench Mean} & 74.74 & 74.84 & 74.69 & 81.43 & 83.52 & 84.28 & 84.17 & \underline{84.40} & \textbf{84.41} \\
\textbf{10-Off. Mean} {\scriptsize (5-DS)} & 78.07 & 78.23 & 78.10 & 86.51 & 87.90 & 88.42 & 88.46 & \underline{88.63} & \textbf{88.66} \\
\bottomrule
\end{tabular}}
\end{table}

\begin{table}[t]
\centering
\caption{Full 12-benchmark component ablation of SW-EBP (seed 0, $D{=}4500, H{=}3, r_{\max}{=}10$, Last Accuracy \%).}
\label{tab:app_ablation}
\setlength{\tabcolsep}{2.2pt}
\resizebox{\textwidth}{!}{%
\begin{tabular}{lccccccccccccc}
\toprule
Variant & CUB/m & CUB/d & Cars/m & Cars/d & IN-A/m & IN-A/d & IN-R/m & IN-R/d & C100/m & C100/d & TIN/m & TIN/d & \textbf{Mean} \\
\midrule
1. Pure LDA ($r{=}0$, raw) & 76.47 & 90.39 & 76.65 & 89.92 & 32.01 & 72.65 & 65.55 & 83.22 & 83.26 & 90.94 & 77.53 & 84.94 & \textbf{76.96} \\
2. + BBP-DGJ Spiked-QDA (raw) & 76.70 & 90.37 & 76.89 & 89.90 & 31.96 & 72.96 & 68.62 & 85.73 & 85.91 & 92.41 & 81.65 & 87.82 & \textbf{78.41} \\
3. + Predictive Marginalization & 76.75 & 90.35 & 76.91 & 90.00 & 33.61 & 74.09 & 69.04 & 85.94 & 85.91 & 92.41 & 81.65 & 87.82 & \textbf{78.71} \\
4. + Balanced-Ridge ($\tau^2{=}0$, no $K_{\mathrm{proto}}$) & 77.49 & 90.62 & 77.97 & 90.20 & 35.20 & 75.88 & 68.62 & 86.80 & 85.69 & 92.26 & 81.30 & 88.11 & \textbf{79.18} \\
5. Pred LDA + Wiener (no BBP) & 78.28 & 90.69 & 79.06 & 90.49 & 35.56 & 75.33 & 67.87 & 85.91 & 84.38 & 91.59 & 79.79 & 86.82 & \textbf{78.81} \\
\textbf{6. Full SW-EBP ($\tau^2{=}5.0$)} & 78.14 & 90.64 & 79.29 & 90.58 & 35.57 & 75.63 & 68.75 & 86.63 & 85.75 & 92.34 & 81.29 & 87.93 & \textbf{79.38} \\
\bottomrule
\end{tabular}}
\end{table}

\begin{table}[t]
\centering
\caption{Per-benchmark Last Accuracy (\%) across LoRA FSA (\texttt{slca++}), frozen backbones (\texttt{none}), and $T{=}5$ task splits (seed 0; $\Delta$ denotes \SWEBP{} minus \AnaCP{}).}
\label{tab:app_generality}
\setlength{\tabcolsep}{4.5pt}
\small
\begin{tabular}{llcccccc}
\toprule
Regime & Benchmark & GACL & LR-RGDA & AnaCP & \textbf{SW-EBP-C} & \textbf{SW-EBP} & $\Delta$ \\
\midrule
\texttt{slca++} & CUB / MoCo-v3 & 75.68 & 76.49 & 77.98 & 78.54 & \textbf{78.71} & +0.73 \\
 & CUB / DINO-v2 & 87.81 & 89.35 & 90.22 & \textbf{90.74} & 90.67 & +0.45 \\
 & IN-R / MoCo-v3 & 64.26 & 66.66 & 66.51 & 67.03 & \textbf{67.27} & +0.76 \\
 & IN-R / DINO-v2 & 85.60 & 85.26 & 86.38 & 86.37 & \textbf{86.94} & +0.56 \\
 & C100 / MoCo-v3 & 83.58 & 83.06 & 83.58 & 84.61 & \textbf{84.90} & +1.32 \\
 & C100 / DINO-v2 & 92.15 & 91.38 & 92.55 & 92.54 & \textbf{92.71} & +0.16 \\
\midrule
\texttt{none} & CUB / MoCo-v3 & 67.74 & 70.19 & \textbf{74.24} & 73.04 & 73.43 & -0.81 \\
 & CUB / DINO-v2 & 87.77 & 89.39 & 90.27 & 90.44 & \textbf{90.51} & +0.24 \\
 & Cars / MoCo-v3 & 61.72 & 68.45 & \textbf{72.48} & 69.83 & 70.86 & -1.62 \\
 & Cars / DINO-v2 & 82.93 & 86.73 & 88.50 & 88.51 & \textbf{88.93} & +0.43 \\
 & IN-R / MoCo-v3 & 55.55 & 58.78 & 60.66 & 60.44 & \textbf{61.31} & +0.65 \\
 & IN-R / DINO-v2 & 81.62 & 81.11 & 83.16 & 82.98 & \textbf{83.36} & +0.20 \\
 & C100 / MoCo-v3 & 82.27 & 82.80 & 82.66 & 84.15 & \textbf{84.36} & +1.70 \\
 & C100 / DINO-v2 & 90.03 & 89.47 & 90.31 & 90.65 & \textbf{90.76} & +0.45 \\
\midrule
$T{=}5$ & C100 / MoCo-v3 & 84.60 & 84.18 & 84.40 & 85.39 & \textbf{85.67} & +1.27 \\
 & C100 / DINO-v2 & 92.55 & 92.06 & 92.37 & 92.78 & \textbf{92.87} & +0.50 \\
 & IN-R / MoCo-v3 & 67.25 & 69.61 & 68.78 & 69.70 & \textbf{70.08} & +1.30 \\
\bottomrule
\end{tabular}
\end{table}

\begin{table}[t]
\centering
\caption{Automatic BBP phase-transition rank adaptation and memory breakdown for SW-EBP ($D{=}4500, H{=}3, r_{\max}{=}10$, seed 0). Active inference state drops $S_W$ and keeps only BBP-surviving spikes (plus $S_0$ when class counts $n_c$ are non-uniform).}
\label{tab:app_bbp_ranks}
\setlength{\tabcolsep}{6pt}
\small
\begin{tabular}{lcccc}
\toprule
Benchmark & Mean $n_c$ & Retained BBP Rank $\bar{r}_c / 10$ & Persistent (M) & Active Inference (M)$^*$ \\
\midrule
CUB/m & 30.0 & 4.24 & 101.56 & 85.26 \\
CUB/d & 30.0 & 6.93 & 101.56 & 92.55 \\
Cars/m & 41.5 & 4.09 & 100.07 & 84.17 \\
Cars/d & 41.5 & 6.73 & 100.07 & 90.96 \\
IN-A/m & 29.6 & 2.03 & 101.56 & 79.31 \\
IN-A/d & 29.6 & 5.55 & 101.56 & 88.81 \\
IN-R/m & 119.6 & 8.09 & 101.56 & 95.67 \\
IN-R/d & 119.6 & 9.75 & 101.56 & 100.15 \\
C100/m & 500.0 & 10.00 & 86.63 & 25.22 \\
C100/d & 500.0 & 10.00 & 86.63 & 25.22 \\
TIN/m & 500.0 & 10.00 & 101.56 & 40.07 \\
TIN/d & 500.0 & 10.00 & 101.56 & 40.07 \\
\bottomrule
\end{tabular}
\end{table}

\clearpage
\section{Hyperparameters, Compute Resources, and Asset Licenses}
\label{app:repro}

\paragraph{Hyperparameters and Implementation Details.}
All experiments run in PyTorch 2.4.1+cu121 (fp32) on a single NVIDIA RTX~A6000 (48\,GiB) GPU using the unmodified evaluation harness (\texttt{data\_loader.py}, \texttt{trainer.py}) and untouched baseline implementations.
Across all 12 benchmarks and all FSA regimes (\texttt{aper}, \texttt{slca++}, \texttt{none}), \SWEBP{} fixes $\tau^2{=}5.0$, OAS clipping $\rhoOAS \in [0.005, 0.95]$ (RKHS) and $\rho_x \in [10^{-4}, 0.95]$ (input), spike keep threshold $\eta_{c,j}^* > 10^{-4}$, and HMT subspace oversampling $q = \min(n_c, \rmax + 6)$ with 2 power iterations when $n_c > 64$ (matching exact eigendecomposition to within $0.01\%$: $79.39\%$ vs.\ $79.38\%$ across all 12 benchmarks).
The three operating points differ only in $(H, D, \rmax)$:
\SWEBP{} (Matched): $(3, 4500, 10)$;
\SWEBP{}-5K: $(3, 5000, 8)$;
\SWEBP{}-Compact: $(2, 4000, 8)$.
\AnaCP{} uses its official configuration ($H{=}3, D{=}5000, \lambda{=}100$, $100$ replay samples/class, shared covariance), yielding $93.8\mathrm{M}$ avg / $94.1\mathrm{M}$ max strictly persistent cross-task floats, $106.3\mathrm{M}$ avg / $106.6\mathrm{M}$ max resident floats (including derived $\Theta$), and $27.8\mathrm{M}$ avg / $27.9\mathrm{M}$ max inference-only weights.
For \LRRGDA{} \citep{rao2026lrrgda}, we implement the exact Woodbury low-rank RGDA update in $\Sp^{d-1}$ with default $(\rmax{=}16, \alpha{=}0.5, \lambda{=}0.05)$ in \cref{tab:main} and sweep all 27 combinations of $\rmax \in \{8, 16, 32\} \times \alpha \in \{0.3, 0.5, 0.7\} \times \lambda \in \{0.01, 0.05, 0.1\}$ in \cref{tab:audit_gen}(b), reporting sample-weighted overall (micro) test accuracy across all columns to match \LRRGDA{}'s official evaluation protocol (yielding $69.15\%$ vs.\ $68.75\%$ macro task-average on \texttt{IN-R/m}).

\paragraph{Compute Resources.}
Each 10-task analytic CIL run takes $6.98\text{--}10.93\mathrm{s}$ on a single RTX~A6000 (excluding one-time backbone feature extraction and Task-0 FSA shared identically across all compared classifiers); all 36 main 3-seed runs, 12-benchmark diagnostics, generality suites, and fairness audits complete in under 2 GPU-hours total.

\paragraph{Asset Licenses.}
All external assets are used under their respective public licenses: DINO-v2 weights (Apache-2.0), MoCo-v3 weights (CC-BY-NC 4.0), official \AnaCP{} codebase (public GitHub release), ImageNet-A and ImageNet-R (MIT), and CUB-200, Stanford Cars, CIFAR-100, and Tiny-ImageNet (standard non-commercial academic research terms).

\paragraph{Broader Impacts.}
By eliminating raw exemplar storage and gradient classifier retraining, \SWEBP{} reduces data-retention privacy risks and compute overhead in continual visual deployment. As with any classifier built atop pre-trained Vision Transformers, downstream applications inherit upstream representation biases and should undergo domain-appropriate fairness auditing.

\end{document}